\documentclass[conference]{IEEEtran}

\usepackage{graphicx}
\usepackage{amsmath}
\usepackage{amssymb}
\usepackage{booktabs}
\usepackage{tabularx}
\usepackage{xcolor}
\usepackage{hyperref}
\usepackage{siunitx}
\usepackage[font=small]{caption}

\hypersetup{
  colorlinks=true,
  linkcolor=black,
  citecolor=[rgb]{0.0,0.35,0.65},
  urlcolor=[rgb]{0.0,0.35,0.65}
}

\title{Sensorless Bilateral Force Feedback for\\Low-Cost Scaled Teleoperation}

\author{\IEEEauthorblockN{Leonardo Camacho Pel\'{a}ez}
\IEEEauthorblockA{University of Edinburgh\\
\texttt{leocamacho707@gmail.com}}}

\makeatletter
\ifCLASSOPTIONconference
\def\@maketitle{\newpage
\bgroup\par\vskip\IEEEtitletopspace\vskip\IEEEtitletopspaceextra\centering%
   \vskip0.2em{\Huge\ifCLASSOPTIONtransmag\bfseries\LARGE\fi\@IEEEcompsoconly{\sffamily}\@IEEEcompsocconfonly{\normalfont\normalsize\vskip 2\@IEEEnormalsizeunitybaselineskip
   \bfseries\Large}\@IEEEcompsocnotconfonly{\vskip 0.75\@IEEEnormalsizeunitybaselineskip}\@title\par}\relax
   \@IEEEcompsocnotconfonly{\vskip 0.5\@IEEEnormalsizeunitybaselineskip}\vskip1.0em\par%
   {\@IEEEspecialpapernotice\mbox{}\vskip\@IEEEauthorblockconfadjspace%
    \mbox{}\hfill\begin{@IEEEauthorhalign}\@author\end{@IEEEauthorhalign}\hfill\mbox{}\par}\relax
   \vskip 1.2em
   \begin{minipage}{\textwidth}
      \centering
      \includegraphics[width=\textwidth]{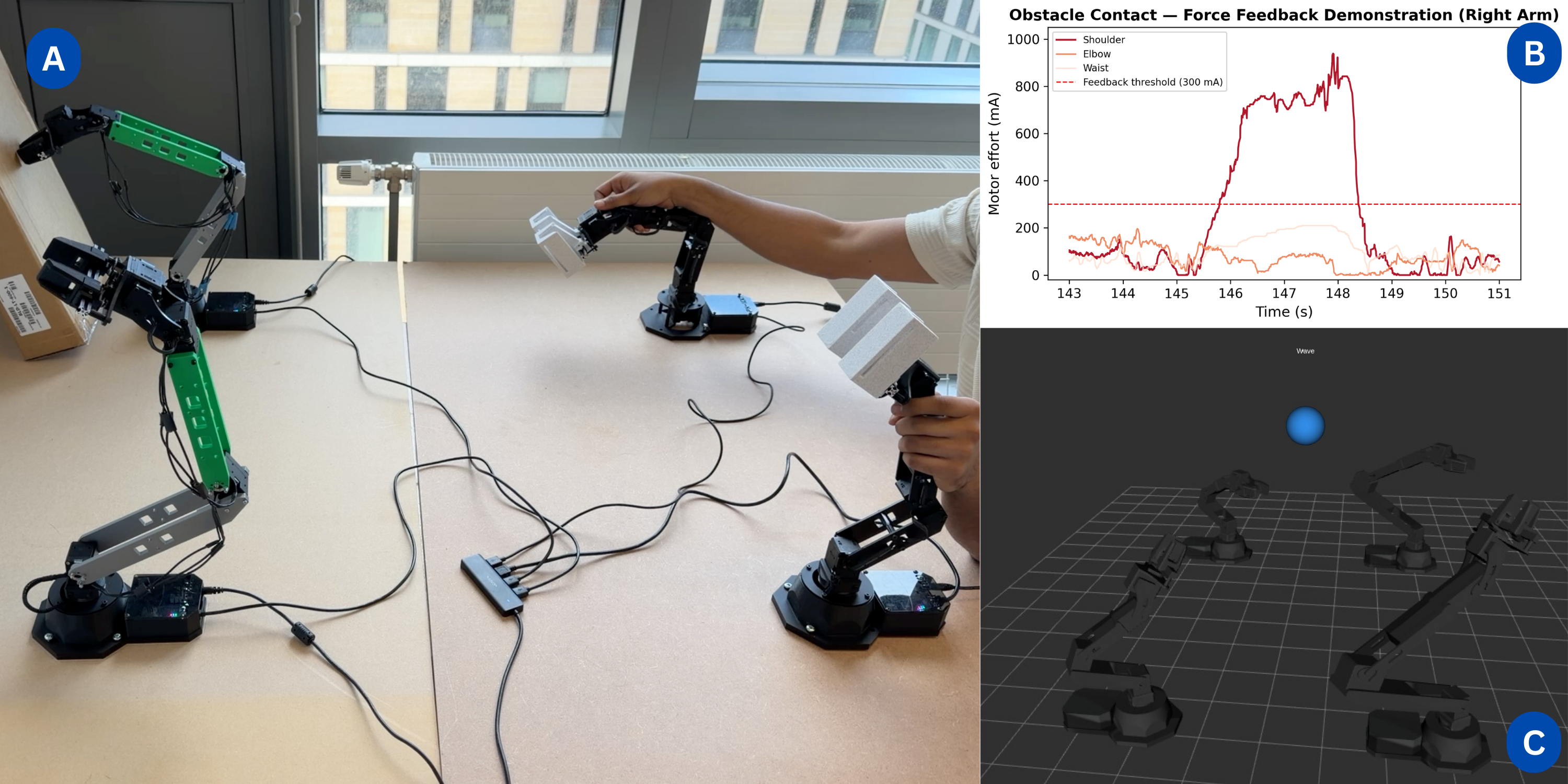}
      \par\vspace{0.35em}
      {\footnotesize Fig.~1: \textbf{A \$3,000 robot that pushes back.} (A)~The operator moves two small leader arms (right); two followers, built at twice the scale, copy them (left). (B)~Motor effort in one follower during a collision. Shoulder current (dark red) climbs past the \SI{300}{\milli\ampere} threshold (dashed), and the leader resists the operator's hand. (C)~The software's live 3D view of all four arms.\par}
   \end{minipage}\par
\par\addvspace{0.5\baselineskip}\egroup}
\fi
\makeatother

\begin{document}

\maketitle
\setcounter{figure}{0}
\refstepcounter{figure}\label{fig:hero}

\begin{abstract}
Low-cost teleoperation has put capable robot arms on ordinary desks, but it leaves the operator numb: the robot can hit a wall and the hand guiding it feels nothing. Restoring touch usually means buying force sensors that can cost more than the robot. We show how far you can get without them. The motors that carry the arm's weight already report the current they draw, which rises when they strain, and we turn that signal into resistance at the operator's hand. The result is a two-handed platform with force feedback and 3D-printed followers at twice the scale of their leaders, for about \$3,000. With the robot hidden from view, the 14 operators with complete records detected 91\% of obstacles, with a 20\% false-alarm rate, and users rated the system 7 out of 7 for ease of learning (median). The weakness is gravity. When the arm reaches out, its motors strain against its own weight, and that strain is passed to the operator too. In the postures where the robot struggles most, the operator has to fight it as well. We tried three ways to tell weight from contact without a model of the arm. Each helped in bench trials, and each failed for a different physical reason. What is missing is an estimate of how much of the effort is the arm's own weight. Code, CAD files and video are at \url{https://leocamacho.co/teleop}.
\end{abstract}

\section{Introduction}

Reach into a dark cupboard and your hand tells you when it meets the back wall. Teleoperate a low-cost robot into the same cupboard and nothing tells you. The arm presses on, and you find out when something breaks.

Most low-cost teleoperation works this way. ALOHA~\cite{zhao2023aloha}, GELLO~\cite{wu_2024_gello} and the Koch arm~\cite{koch2024} brought teleoperation from industrial laboratories to ordinary desks, and robot learning has flourished on the demonstrations they collect. But in all three, information flows one way: the operator moves a \emph{leader} arm, a \emph{follower} arm copies it, and no force returns. The usual remedies are a force sensor, which can cost more than the robot, or a carefully identified model of the arm.

There is a cheaper signal, and it is already there. A motor that meets resistance draws more current, and hobby-grade servos report this many times a second. If the leader pushes back whenever the follower's motors strain, the operator should feel what the robot touches.

We built a complete system to find out how far this idea goes. Two commercial tabletop arms lead two 3D-printed followers at twice their scale (Fig.~\ref{fig:hero}), and the feedback law is a threshold and a gain. People who could not see the robot could usually tell when it had hit something. But an arm that reaches out also strains, against its own weight, and the operator feels that strain as if it were contact.

This paper makes three contributions:
\begin{itemize}
    \item \textbf{A system.} An open, two-handed teleoperation platform with force feedback and double-scale followers, for about \$3,000 in parts.
    \item \textbf{A measurement.} A study of how well operators detect contact they cannot see, including when they report contact that is not there.
    \item \textbf{A boundary.} An account of how the arm's posture turns its own weight into false contact, and why three natural fixes that avoid modelling the arm each fail in their own way.
\end{itemize}
Code, CAD files and video are at \url{https://leocamacho.co/teleop}.

\section{Related Work}

\textbf{Affordable teleoperation.} ALOHA showed that two-handed manipulation precise enough to open a condiment cup is possible with a budget of about \$20,000~\cite{zhao2023aloha}. GELLO reduced the leader to a \$300 printed replica of the follower~\cite{wu_2024_gello}; the Koch arm~\cite{koch2024} and U-Arm~\cite{zou_2025_uarm} went lower still. In their published form, none returns force. GELLO's authors give the reason: the motors they chose have too little torque to push back.

\textbf{Force feedback without force sensors.} A second line of work puts touch back. ALPHA-$\alpha$ and Bi-ACT estimate contact forces with observers running at 1\,kHz, on a four-arm platform of about \$8,700~\cite{kobayashi2024}. Input-gated teleoperation limits the leader according to the follower's effort, with little tuning; on full arms, it first subtracts the arm's own weight, computed from the joint angles~\cite{kanai2025}. Others obtain the force from research-grade arms that already estimate it~\cite{sujit_2025_improving,liu2025factr}, from a sensor in the gripper~\cite{echo2025}, or from an identified model of the arm's dynamics~\cite{fast_bilateral2025}. We take the simplest route, reflecting the raw signal with no model at all, and ask where it breaks. To our knowledge, ours is the first reported system to combine sensorless force feedback with 3D-printed followers at twice the leader's scale in a two-handed platform at this price.

\textbf{The underlying trade-off.} Lawrence showed that a teleoperator cannot be both perfectly stable and perfectly transparent~\cite{lawrence_1993_stability}. Using motor effort in place of a force sensor is long established where friction and gravity can be modelled~\cite{morante2016}. We ask what remains when they are not.

\section{The System}

\subsection{Followers at Twice the Scale}

\begin{figure}[t]
    \centering
    \includegraphics[width=\columnwidth]{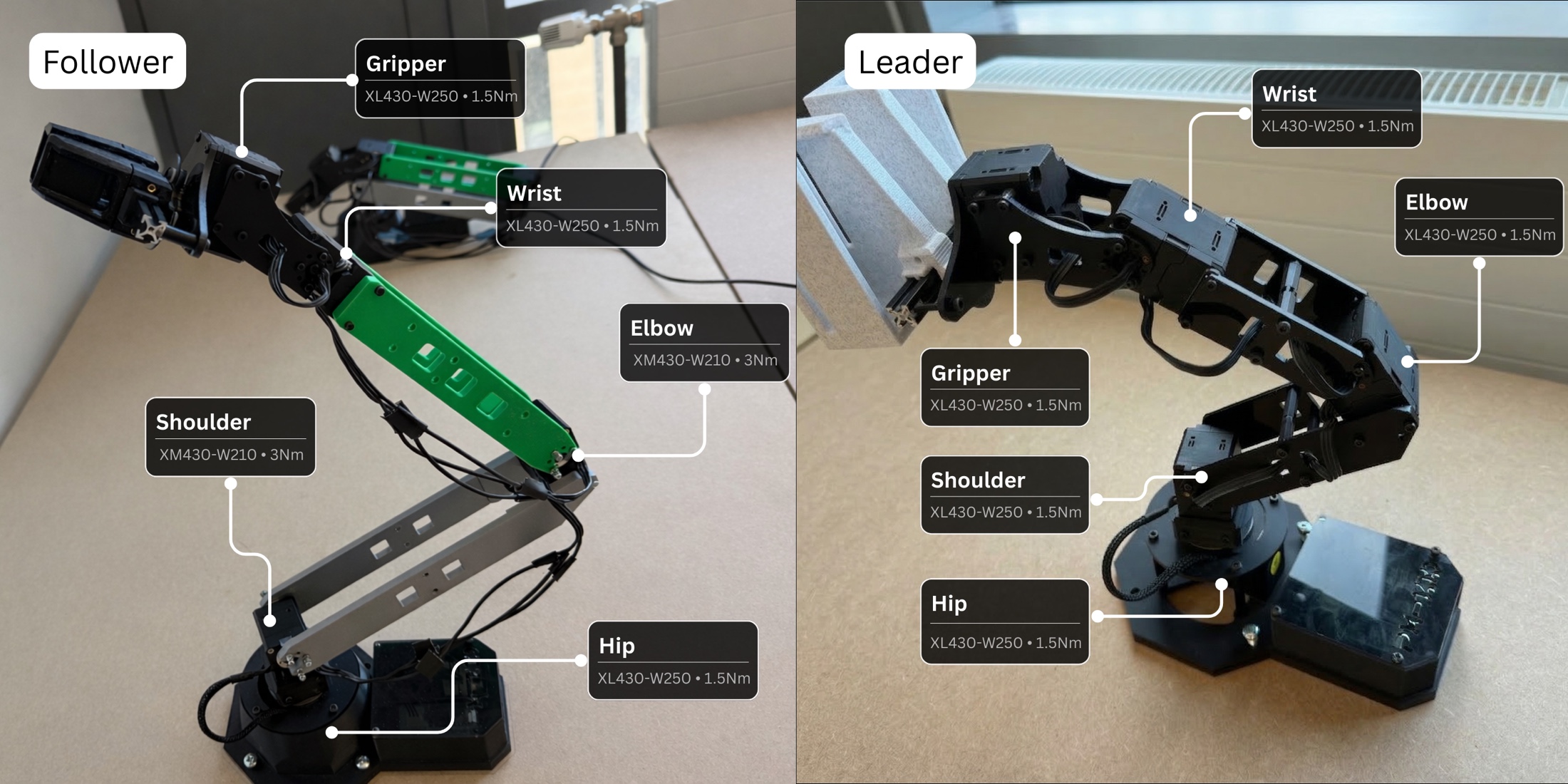}
    \caption{\textbf{Strength only where it is needed.} The follower (left) has an upper arm and forearm twice as long as the leader's (right). Only its shoulder and elbow, which carry the arm's weight, get the stronger and more expensive motor.}
    \label{fig:hardware}
\end{figure}

Each leader is a PincherX-100, a small commercial arm with four joints and a gripper~\cite{px100specs}. Each follower is the same arm with its upper arm and forearm 3D-printed at twice the length (Fig.~\ref{fig:hardware}); the gripper keeps its original size. The followers copy the leaders' joint angles one for one.

An arm cannot simply be printed larger. Doubling the mesh doubles the motor sockets too, and the motors no longer fit. We therefore cut each link into motor mounts, kept at their original size, and the spans between them, which we stretched.

Weight is the harder problem, because gravity's pull on the shoulder grows faster than the arm does~\cite{waldron2000}. Before building, we estimated from the arm's CAD model that the outstretched follower could need about \SI{1.5}{\newton\metre} at the shoulder, which is everything the original XL430 motor can deliver before it stalls~\cite{xl430manual}. A stronger motor, the XM430, delivers twice that but costs twelve times as much~\cite{xm430manual}. So we paid for strength only where gravity demands it: XM430s at the shoulder and elbow, XL430s everywhere else. Compared with using XM430s at every joint, this cuts the cost of each follower's motors by 55\%, from \$1,667 to \$749. The full set of four arms, power supplies and adapters comes to about \$3,000, roughly a seventh of ALOHA's reported budget.\footnote{Motor list prices from March 2026: \$333.39 (XM430-W210) and \$27.50 (XL430-W250). The total includes estimated prices for the leader arms.}

\subsection{Turning Effort into Touch}
\label{sec:feedback}

Thirty times a second, the system reads the effort $e_j$ of each of the follower's four arm joints and drives the matching leader joint against it. The gripper gets no feedback.
\begin{equation}
    u_j =
    \begin{cases}
        -\operatorname{sgn}(e_j)\,\min\!\big(k\,(|e_j|-\theta),\,u_{\max}\big) & |e_j| > \theta\\
        0 & \text{otherwise.}
    \end{cases}
    \label{eq:feedback}
\end{equation}
Below the threshold $\theta = \SI{300}{\milli\ampere}$, the operator feels nothing extra. Above it, resistance grows with effort, so a harder collision pushes back harder. The cap $u_{\max}$ limits the leader to about 40\% of full drive, and light smoothing keeps it from buzzing.\footnote{Leaders run in PWM mode, followers in position mode. $k = 0.5$ PWM units per mA; $u_{\max} = 350$ of 885 units; exponential smoothing with weight 0.15 on the new sample; changes smaller than 20 units are not sent. The shoulder and elbow motors measure current directly. The other joints' motors report only an estimated load, which the driver converts as if it were current, so their milliamp values are nominal.} There is no force sensor, no observer and no model of the arm.

The threshold sits comfortably above the noise: an idle motor draws 20--\SI{50}{\milli\ampere}, while the collision in Fig.~\ref{fig:effort}a peaks above \SI{900}{\milli\ampere}.

\textbf{Touch has a cost.} A leader motor can push back only while it is switched on, and a motor that is switched on resists being turned by hand. The gearbox makes this worse: drag at the rotor that grows with speed is multiplied, at the output, by the square of the gear ratio, here 258.5:1. The operator therefore feels some stiffness even when the robot touches nothing.

\subsection{Keeping Two Large Arms Safe}

A double-scale arm that loses power falls. On shutdown, the software keeps the motor drivers alive until both followers have lowered themselves to rest. On startup, each follower moves slowly to meet its leader rather than leaping to it. A virtual wall down the middle of the table freezes a follower that tries to cross into the other's space.

\section{What Can People Feel?}

\subsection{Study}

Twenty-three university students aged 18--24 used the system with force feedback on. After an introduction and free practice, they took part in a detection task and a survey.

\textbf{Detection.} A cardboard screen hid the follower. The participant extended the leader arm; on about half of the trials, the experimenter placed an arm in the follower's path. After each trial, the participant said whether the robot had hit something. Most completed six trials, in varied order.

We have usable scores for 20 participants. For 14 we recorded every answer (84 trials), so we can separate missed obstacles from false alarms. For the other six we recorded only the number correct (48 trials). Records for three more were unusable.

\textbf{Survey.} Twenty-two participants rated five statements from 1 (strongly disagree) to 7 (strongly agree).

\subsection{Results}

\begin{table}[t]
    \centering
    \caption{Obstacle detection with the robot hidden. Guessing would score about 50\%.}
    \label{tab:detection}
    \small
    \begin{tabular}{@{}lrr@{}}
        \toprule
        & \textbf{Trials} & \textbf{Rate} \\
        \midrule
        \multicolumn{3}{@{}l}{\emph{Every answer recorded (14 people)}}\\
        \quad Obstacles detected & 40 of 44 & 91\% \\
        \quad False alarms & 8 of 40 & 20\% \\
        \quad All answers correct & 72 of 84 & 86\% \\
        \addlinespace
        \multicolumn{3}{@{}l}{\emph{Only the score recorded (6 people)}}\\
        \quad All answers correct & 34 of 48 & 71\% \\
        \addlinespace
        \textbf{Everyone (20 people), correct} & \textbf{106 of 132} & \textbf{80\%} \\
        \bottomrule
    \end{tabular}
\end{table}

\textbf{People can feel contact.} Across all 20 participants, 80\% of answers were correct (Table~\ref{tab:detection}). Among the 14 with full records, operators caught 40 of 44 obstacles, and half of them made no mistakes at all. The six with only a total score did worse, at 71\%, and we cannot tell which kind of error they made.

\textbf{They also feel things that are not there.} All eight false alarms came from four people; the other ten never raised one. One participant reported an obstacle on every trial. That is what we would expect if some operators read the arm's weight as contact. Asked what was difficult, six participants described resistance or heaviness in moving the arm, and three of them named gravity. One wrote that pulling the arm back ``adds some unexpected resistance sometimes.''

\textbf{Survey} (Table~\ref{tab:survey}). Participants found the system easy to learn, with 14 of 22 giving the highest rating. The lowest-rated statement concerned telling an obstacle from the arm's own stiffness, which is where the arm's weight should cause trouble. The most common complaint was different: ten comments said that the leader's gripper was too stiff, a consequence of its gearbox.

\begin{table}[t]
    \centering
    \caption{Survey responses (22 people, 7-point scale).}
    \label{tab:survey}
    \small
    \setlength{\tabcolsep}{3.5pt}
    \begin{tabular}{@{}lccc@{}}
        \toprule
        \textbf{Statement} & \textbf{Median} & \textbf{Mean} & \textbf{SD} \\
        \midrule
        The system was easy to learn & 7 & 6.50 & 0.80 \\
        I could feel contact & 6 & 6.23 & 0.81 \\
        The feedback was strong enough to use & 6 & 6.09 & 0.97 \\
        I felt in control & 6 & 5.91 & 0.87 \\
        I could tell obstacles from stiffness & 6 & 5.64 & 1.26 \\
        \bottomrule
    \end{tabular}
\end{table}

\textbf{What the study cannot show.} Feedback was always on, so we cannot say how much of this performance it accounts for; participants may also have used the sound of the motors. The obstacle was a person's arm, not a calibrated one. These results describe how well the whole system conveys contact, not the effect of feedback alone.

\section{When the Robot Strains, So Does the Operator}
\label{sec:gravity}

\begin{figure}[t]
    \centering
    \includegraphics[width=\columnwidth]{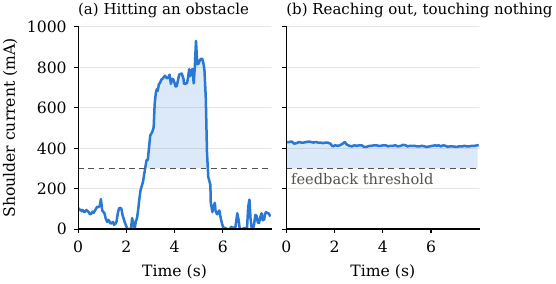}
    \caption{\textbf{Weight looks like contact.} Shoulder current in a follower over eight seconds; shading marks when the operator is pushed back. (a)~The arm hits an obstacle, then is released. (b)~The arm is held outstretched and touches nothing, yet it stays above the threshold throughout.}
    \label{fig:effort}
\end{figure}

How hard the shoulder works depends on where the arm is. Folded, or pointing upwards, the arm's weight sits close to the joint and costs little to hold. As the arm reaches out, the same weight acts at the end of a longer lever, and the pull on the shoulder is greatest when the arm is horizontal. Doubling the length of the arm makes that lever longer still.

Our feedback law passes on effort whatever its cause. So when the follower reaches into one of these demanding postures and starts to fight gravity, the leader starts to fight the operator (Fig.~\ref{fig:effort}). In our recording, the outstretched shoulder drew about \SI{410}{\milli\ampere} to hold up nothing but itself, well past the \SI{300}{\milli\ampere} threshold. The resistance does not help the operator hold the pose, and it does not ease when they try to pull back. The robot is at its weakest, and the operator has to work hardest.

Motor effort is a sum:
\begin{equation}
    e = \underbrace{g(q)}_{\text{gravity}} + \underbrace{c}_{\text{contact}} + \underbrace{f(\dot q)}_{\text{friction}} + \underbrace{m(q,\dot q,\ddot q)}_{\text{motion}}.
    \label{eq:sum}
\end{equation}
The operator wants $c$. The motor reports $e$. The gravity term $g(q)$ changes with the arm's posture $q$, so no fixed threshold removes it: one high enough to ignore the outstretched arm would also ignore a moderate touch.

It is tempting to look for some other sign that separates contact from weight. We tried three on the bench (Table~\ref{tab:fixes}).

\begin{table}[t]
    \centering
    \caption{Three ways to tell contact from weight without a model.}
    \label{tab:fixes}
    \small
    \begin{tabularx}{\columnwidth}{@{}>{\raggedright\arraybackslash}p{0.23\columnwidth}>{\raggedright\arraybackslash}X>{\raggedright\arraybackslash}X@{}}
        \toprule
        \textbf{Push back when\ldots} & \textbf{The hope} & \textbf{What broke it} \\
        \midrule
        effort \emph{changes} quickly & Contact is sudden; weight shifts slowly & Gentle contact is slow too \\
        \addlinespace
        the follower \emph{lags} & Weight does not stop the arm; obstacles do & The lag appears only after the collision \\
        \addlinespace
        the follower is \emph{stuck} & A loaded arm still moves; a blocked one does not & A pause looks the same as a wall \\
        \bottomrule
    \end{tabularx}
\end{table}

\textbf{Watch for sudden change.} A collision is abrupt, while gravity shifts gradually as the arm moves. Responding to the rate of change of effort did remove some false contacts. But pressing slowly into something soft is gradual as well, and it disappeared with them. Differentiating also amplified the noise, and the smoothing needed to calm it brought back the delay we were trying to avoid.

\textbf{Watch for lag.} A follower that carries only its own weight still keeps up with its leader; a blocked one falls behind. This handled gravity better, because it ignores effort altogether. But lag takes time to build after a collision, and by the time there was enough to act on, the feedback felt sluggish.

\textbf{Watch for being stuck.} High effort \emph{and} no movement should mean that something is in the way. This came closest, and it worked while the arm was moving. Then the operator paused with the arm outstretched. High effort, no movement, no obstacle: the leader stiffened, and the false contact was back.

These were bench trials judged by feel, not measured comparisons, and a cleverer rule may do better than any of the three. But the last failure shows why rules of this kind struggle. A still arm holding itself up and a still arm pressing on a wall can produce the same current at the same velocity. Telling them apart requires knowing how much current the pose alone should need.

That quantity is $g(q)$, and it can be computed. A model of the arm, built by weighing the links and locating their centres of mass~\cite{lynch2017modern} or fitted to recorded motion~\cite{fast_bilateral2025}, gives the effort that each posture should need. Subtract it, and what remains is much closer to contact. Related systems already do this~\cite{kanai2025,fast_bilateral2025}. Ours does not, and in hindsight it should have: for an arm this long, gravity compensation belongs in the first version of the feedback law. The hardware allows it where it matters, because the shoulder and elbow, which carry the weight, are the joints whose motors measure current.

\section{Discussion}

\textbf{For builders.} Motor effort is worth using today. It costs nothing extra on hardware that already reports it, and in our study, people using it caught most collisions they could not see. But the longer the arm, the sooner its own weight reaches the operator's hand. A builder who can add only one thing should add gravity compensation at the shoulder.

\textbf{For researchers.} Two experiments would settle what we could not. The first is to repeat the detection task with feedback switched on and off, which would isolate what feedback contributes. The second is to subtract a gravity model and count the false alarms again. If our account is right, most of them should disappear.

\section{Conclusion}

Cheap robot arms already have a crude sense of touch. Passing it to the operator took no new sensors, and people who could not see the robot could usually tell when it had hit something. What the signal cannot do is separate contact from the arm's own weight. The next step is to subtract that weight with a gravity model at the shoulder and elbow, and to count how many false alarms disappear.

\section*{Acknowledgements}
The author thanks Garry Ellard for supervision and the study participants for their time. This work was carried out as an undergraduate dissertation at the University of Edinburgh. This is a revised version of a preprint released in April 2026 (doi:10.13140/RG.2.2.31526.28487). Anthropic's Claude was used to help draft and edit this paper and to write parts of the ROS~2 software; the author takes responsibility for all content.

\bibliographystyle{IEEEtran}
\bibliography{references}

\end{document}